\documentclass[conference]{IEEEtran}
\IEEEoverridecommandlockouts
\usepackage{cite}
\usepackage{amsmath,amssymb,amsfonts}
\usepackage{algorithmic}
\usepackage{graphicx}
\usepackage{textcomp}
\usepackage{xcolor}
\usepackage{booktabs}
\usepackage{url}
\def\BibTeX{{\rm B\kern-.05em{\sc i\kern-.025em b}\kern-.08em
    T\kern-.1667em\lower.7ex\hbox{E}\kern-.125emX}}
\begin{document}

\title{Training-Free Improvement with Translation-Instruction Soft-Token Injection for Indonesian Retrieval Augmented Generation}

\author{%
\IEEEauthorblockN{%
Tjeng Wawan Cenggoro\textsuperscript{1,2,3},
Ganjar Widiatmansyah\textsuperscript{4},
Evan Purnama\textsuperscript{4}%
}
\IEEEauthorblockA{%
\textsuperscript{1}Lintasarta, Jakarta, Indonesia \\
\textsuperscript{2}Bioinformatics and Data Science Research Center, Bina Nusantara University, Jakarta 11480, Indonesia \\
\textsuperscript{3}Computer Science Department, School of Computer Science, Bina Nusantara University, Jakarta 11480, Indonesia \\
\textsuperscript{4}Qiscus, Jakarta Indonesia \\
tjeng.cenggoro@binus.ac.id, \{ganjar, e\}@qiscus.com 
}%
}

\maketitle

\begin{abstract}
Off-the-shelf multilingual text-embedding models often underperform on Indonesian relative to high-resource languages such as English, and the usual remedy, fine-tuning, is costly and must be repeated whenever the base model changes. We study whether embedding quality on Indonesian can be improved without any parameter updates, using only interventions on the model input. We first show that prepending or appending a short natural-language translation-instruction to each text can shift its embedding toward the representation space of a higher-resource language, where the model is stronger; our hypothesis is that this shift yields a higher-quality embedding vector, one that produces better pairwise similarity and retrieval performance, and we tested this directly on downstream benchmarks. We then propose a training-free method that compresses such an instruction into a single dense vector, a soft token, and injects it directly in embedding space at inference time. The soft token is computed once from an unlabeled corpus by pooling the instruction's token embeddings using the attention each instruction token receives, and is reused across all inputs. Because the injection acts only on the input embedding sequence, it is compatible with standard inference engines such as vLLM. On three Indonesian benchmarks covering semantic relatedness and retrieval, and across five recent open-weight embedding models, a training-free input-side intervention improves over the untuned baseline in most model and task settings ($11$ of $15$): the soft token gives the largest gains on semantic relatedness, especially for strong last-token models. Meanwhile, on retrieval, the effective intervention is model-specific. Some models are improved by both the literal instruction and the soft token, others only by the literal instruction. The best intervention is thus model- and task-dependent, and every variant transfers to a new base model without retraining.
\end{abstract}


\section{Introduction}
Dense text-embedding models are the backbone of modern retrieval, semantic
search, clustering, and retrieval-augmented generation (RAG)~\cite{lewis2020retrieval}. In practice their
dominant deployment is RAG, where the embedding model retrieves the passages that
a language model conditions on; the quality of that retrieval directly bounds the
quality of the generated answer. Although recent models are trained on many
languages, their quality is uneven: performance on high-resource languages such
as English is typically far ahead of performance on mid- and low-resource
languages. Indonesian, despite being one of the most widely spoken languages, is
frequently in the second group, so an Indonesian RAG system built on an
off-the-shelf embedding model inherits this weaker retrieval. This work targets
exactly that setting: improving the retrieval quality of Indonesian text
embeddings for RAG, without touching the model's weights.

The standard way to close this gap is to fine-tune the embedding model on
in-language data. Fine-tuning is effective but expensive: it needs labeled or
mined pairs, GPU training, storage of a new checkpoint, and it must be redone
every time a better base model is released. In a landscape where
state-of-the-art embedding models are replaced every few months, a technique
that improves an \emph{unmodified} model is attractive because it transfers to
the next model for free.

\begin{figure*}[htbp]
    \centering
    \includegraphics[width=1\textwidth]{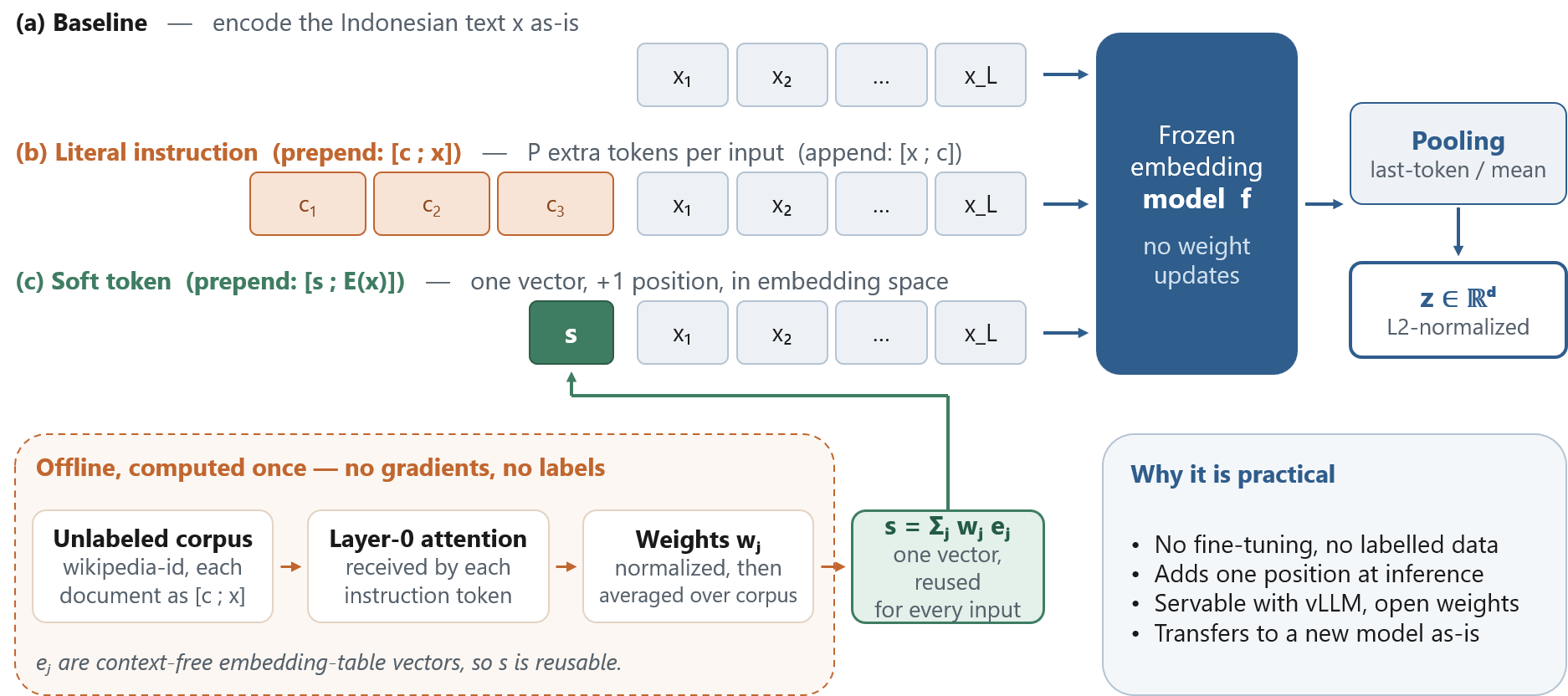}
    \caption{Overview of the three input-side interventions. (a) The baseline
    encodes the Indonesian text as-is. (b) The literal translation-instruction
    variant prepends or appends the instruction tokens $c$ to the input, costing
    $P$ extra tokens. (c) The soft-token variant (ours) replaces those tokens with
    a single vector $s$, computed once offline from an unlabeled corpus by
    attention-weighted pooling, and injected as one extra position in embedding
    space at inference. In all three cases the frozen model $f$ and its native
    pooling are unchanged.}
    \label{fig:overview}
\end{figure*}

This paper studies improvements that act \emph{only on the input} to a frozen
embedding model. Our starting observation is that these models are increasingly
instruction-aware: prefixing a text with a \emph{translation-instruction} such
as \texttt{"translate to english:~"} nudges the model to encode the text as
though it were written in English, a language in which the model is stronger.
This translation-instruction is not merely a hint about task semantics; it is a
deliberate lever to \emph{relocate} the Indonesian input's embedding out of the
sparsely-modeled Indonesian region of representation space and into the
densely-modeled region occupied by a high-resource language. Our working
hypothesis is that this relocation is not merely cosmetic: an embedding that
lands in the high-resource region should be a \emph{higher-quality} vector,
one whose pairwise cosine similarities better reflect true semantic
relatedness and whose nearest neighbors are more often the correct passage,
translating into measurable gains on semantic-relatedness correlation and on
retrieval metrics such as nDCG. We called the two literal-text variants
\emph{prepend} and \emph{append}, depending on where the instruction is placed.
Figure~\ref{fig:overview} summarizes this baseline-versus-literal-instruction
contrast alongside the soft-token variant we introduce next.

Repeating a literal translation-instruction on every input, however, wastes tokens and context, and ties the intervention to a specific tokenization. We therefore propose to distill the translation-instruction into a single dense vector, a \emph{soft token}, and inject it directly into the input embedding sequence in place of the instruction. The soft token is computed once, offline, from an unlabeled corpus (the train split of \texttt{indonesian-nlp/wikipedia-id} on HuggingFace, an Indonesian Wikipedia dump) by measuring how much attention each instruction token receives and pooling the instruction's embedding-table vectors by those weights. At inference the soft token is prepended or appended in embedding space, adding a single position and requiring no change to the model weights. Crucially, this injection can be performed at inference time in production engines such as vLLM~\cite{kwon2023efficient} with a particular configuration, which is only possible with open-weight models; this is what makes the technique practical rather than a laboratory curiosity, though it also means the soft token cannot be tested against closed-weight commercial embedding APIs, which expose no such input-embedding access.

Our contributions are:
\begin{itemize}
\item A training-free translation-instruction \emph{soft-token} for embedding
models, constructed from attention-weighted pooling of the translation
instruction's token embeddings over an unlabeled corpus, and injected in
embedding space at inference.
\item An evaluation on three Indonesian benchmarks (semantic relatedness and two
retrieval tasks) across five recent open-weight embedding models spanning two
pooling families (last-token and all-token).
\item An empirical test of the hypothesis that relocating an embedding into a
high-resource language's representation space improves its downstream quality:
a training-free input-side intervention beats the untuned baseline in most
model and task settings, confirming that the shift translates into measurable gains
in similarity and retrieval performance rather than a purely positional change.
\end{itemize}

\section{Related Work}

\subsection{Steering vectors derived from prompts}
A growing line of work turns a prompt or a behavioral contrast into a vector that
is added to a model's hidden states. Liu \textit{et al.}~\cite{liu2023in} derive
an in-context vector from paired demonstrations by taking the principal direction
between hidden states of unwanted and wanted behaviors, and add it to every token
of a layer. Stolfo \textit{et al.}~\cite{stolfo2025improving} use the difference in means of
the residual stream with and without an instruction as a steering vector, and
search for the most effective layer on held-out data. Heyman and
Vandeputte~\cite{heyman2026steer} extend this by training a model to \emph{estimate} the
steering vector from output differences rather than averaging them. Radevski
\textit{et al.}~\cite{radevski2026compositional} learn compositional steering tokens in the
embedding layer via self-distillation. Most related to us, Davarmanesh
\textit{et al.}~\cite{davarmanesh2026efficient} extract concept vectors and use the
\emph{attention paid to a prefix} as a soft label for selecting where to
intervene. We borrow the idea of attention-to-prefix, but instead of adding a
steering vector to intermediate layers we build a single input-embedding-level
token and inject it as an extra position, which keeps the method compatible with
black-box serving engines.

\subsection{Prompt-based text-embedding improvement}
For sentence embeddings specifically, PromptEOL~\cite{jiang2024scaling} compresses a
sentence into one vector using an ``in one word'' template. Zhang
\textit{et al.}~\cite{zhang2024simple} improve the template with pretended
chain-of-thought and knowledge-enhancement variants, and Cheng
\textit{et al.}~\cite{cheng2025contrastive} add a contrastive auxiliary prompt whose last-token
embedding is subtracted to remove irrelevant information. Liu
\textit{et al.}~\cite{liu2026llm} use an LLM to generate text that is then
prepended, appended, or added in embedding space to improve concept
separability. Our approach-1 baselines are in this family (literal prepend/append),
while our approach-2 soft token replaces the generated or literal text with a fixed,
corpus-derived vector, avoiding per-input LLM calls and token overhead.

\subsection{Steering for language control}
Several methods steer generation or representation toward a target language.
Lopo \textit{et al.}~\cite{lopo2025language} learn per-language latent vectors via linear
discriminant analysis and intervene with their difference at inference. Wang
\textit{et al.}~\cite{wang2025bridging} train a projection that aligns the last-token
hidden state from a source to a target language. Mahmoud
\textit{et al.}~\cite{mahmoud2025improving} learn steering vectors from English versus
non-English data with Direct Preference Optimization (DPO)~\cite{rafailov2023direct} / Mean-Squared Error (MSE) objectives. These methods typically require supervised training of the intervention; our soft token is obtained without labels or gradient updates, from attention statistics on raw text.

\section{Method}

\subsection{Overview and notation}
Let $f$ be a frozen embedding model that maps a token sequence to a single
vector $z \in \mathbb{R}^d$. A text $x$ is tokenized to $(t_1,\dots,t_L)$ with
input embeddings $E(t_i) \in \mathbb{R}^d$ taken from the model's embedding
table $E$. A translation-instruction $c$ (e.g.\ \texttt{"translate to
english:~"}) is tokenized to prefix tokens $(p_1,\dots,p_P)$ with table vectors
$e_j = E(p_j)$. We consider four input-side interventions, none of which change
$f$'s weights.

\subsection{Approach 1: literal translation-instruction prepend/append}
The two literal variants simply concatenate the translation-instruction with the
text before encoding: \emph{prepend} feeds $[c; x]$ and \emph{append} feeds
$[x; c]$ to $f$. The translation-instruction $c$ always names a high-resource
target language (e.g.\
English), so the intervention's goal is to pull $z$ out of the weaker Indonesian
region of the model's representation space and into the better-modeled region
associated with that target language. This is the prompt-engineering baseline
and costs $P$ extra tokens on every input.

\subsection{Approach 2: translation-instruction soft token}
To remove the per-input token cost and the dependence on tokenizing $c$, we
compress the translation-instruction into one vector $s \in \mathbb{R}^d$ that
is computed once and reused. We prepended/appended the literal instruction to each document in an unlabeled corpus (the train split of \texttt{indonesian-nlp/wikipedia-id} on
HuggingFace) and ran a single forward pass with eager attention. From the first attention layer we read the attention \emph{received}
by each prefix position $j$, i.e.\ how much every real query token attends to it.
Averaging over the $H$ heads and summing over the real (non-padding) query
positions $\mathcal{Q}$ of a sentence gives an unnormalized importance
\begin{equation}
r_j \;=\; \sum_{q \in \mathcal{Q}} \frac{1}{H}\sum_{h=1}^{H} A^{(0)}_{h,q,j},
\label{eq:recv}
\end{equation}
where $A^{(0)}$ is the layer-0 attention tensor (heads $\times$ query $\times$
key). We normalized per sentence, $w^{(n)}_j = r_j / \sum_{j'} r_{j'}$, and
averaged over the $N$ corpus sentences to obtain a single global weighting
$w_j = \frac{1}{N}\sum_{n=1}^{N} w^{(n)}_j$, with $\sum_j w_j = 1$. The soft
token is the attention-weighted average of the instruction's \emph{table}
embeddings,
\begin{equation}
s \;=\; \sum_{j=1}^{P} w_j\, e_j .
\label{eq:soft}
\end{equation}
Because $e_j$ are context-free embedding-table vectors, $s$ is reusable and can
be inserted at any position. We computed a prefix variant and a suffix variant of
$s$ from the corresponding instructions.

\subsection{Injection and pooling}
At inference we replace the $P$ instruction tokens by the single soft token in
embedding space. For a text $x$ with input embeddings $E(x)$, the encoder is
driven with
\begin{equation}
\text{prepend:}~[\,s; E(x)\,], \qquad \text{append:}~[\,E(x); s\,],
\end{equation}
and the attention mask is extended by one attended position. No instruction
string is tokenized at inference, and only one extra position is added.

The final sentence embedding $z$ is obtained with the pooling that matches each
model's native recipe. Let $h_i$ be the last-layer hidden state at position $i$
and $m_i$ its attention mask. \emph{Last-token} models use $z = h_{\ell}$ with
$\ell$ the last non-padding position; \emph{all-token} models use mean pooling
$z = (\sum_i m_i h_i)/(\sum_i m_i)$. The injected soft token is an ordinary
position in the sequence, so it participates in whichever pooling the model uses.
Embeddings are $L_2$-normalized and compared by cosine similarity.

\section{Experimental Setup}

\subsection{Models}
We used the top five open-weight models on the MMTEB \texttt{MTEB(Multilingual,
v2)} leaderboard as of July 2026~\cite{enevoldsen2025mmteb}, listed in
Table~\ref{tab:models}. They span two pooling families, which let us test the
technique across both. We restricted to open-weight models because the soft-token
injection must access the input embedding sequence, which is only feasible with
open weights and is what allows the method to be deployed in engines such as
vLLM. This requirement also rules out testing the soft-token variant on the
strongest closed-weight commercial embedding APIs (e.g.\ OpenAI or Cohere
embeddings), since those services expose only a text-in, vector-out interface
with no access to \texttt{inputs\_embeds}; the literal-instruction variants,
by contrast, could still be applied to such APIs.

\begin{table}[htbp]
\caption{Embedding models used in the experiments.}
\begin{center}
\begin{tabular}{@{}lcc@{}}
\toprule
\textbf{Model} & \textbf{Params} & \textbf{Pooling} \\
\midrule
harrier-oss-v1-27b~\cite{harrier-oss-v1-27b}                     & 27B & last-token \\
KaLM-Embedding-Gemma3-12B~\cite{tencent2025kalm}   & 12B & all-token \\
llama-embed-nemotron-8b~\cite{nvidia2025llama} & 8B  & all-token \\
Qwen3-Embedding-8B~\cite{zhang2025qwen3}      & 8B  & last-token \\
Qwen3-Embedding-4B~\cite{zhang2025qwen3}      & 4B  & last-token \\
\bottomrule
\end{tabular}
\label{tab:models}
\end{center}
\end{table}

\subsection{Benchmarks and metrics}
We deliberately restricted the evaluation to semantic-relatedness and retrieval
tasks for a practical reason: in production, text-embedding models are
predominantly used to power RAG, where the
embedding's job is to score how relevant a passage is to a query and to retrieve
the top candidates. Semantic relatedness measures the underlying pairwise
scoring quality, while retrieval measures the end-to-end behavior that a RAG
pipeline depends on; together they reflect how the models are actually deployed.

We evaluated on three Indonesian tasks drawn from the semantic-similarity and
retrieval groups of the LazarusNLP Indonesian sentence-embeddings
suite~\cite{lazarusnlp2024indonesian}: \textbf{SemRel2024}~\cite{ousidhoum2024semrel2024} (semantic textual
relatedness, sentence pairs; reported with Spearman and Pearson correlation),
\textbf{MIRACL}~\cite{zhang2023miracl} (ad-hoc passage retrieval over a pooled corpus),
and \textbf{TyDiQA-GoldP}~\cite{clark2020tydi} (question-to-passage retrieval). For
the two retrieval tasks we reported nDCG@10, MRR@10, and Recall@10.

\subsection{Translation-instructions and target languages}
Each translation-instruction asks the model to translate the text into a target
high-resource language. We tried seven targets: English, Polish, Russian, French, Italian,
Spanish, and Chinese. Six of these are the highest-resource languages reported in
a recent multilingual long-context study~\cite{kim2025one}; Chinese was added
because several of the models may be trained on large Chinese corpora. Each target
was instantiated as a prepend prefix and an append suffix, and the corresponding
soft tokens were derived from those strings.

\subsection{Implementation}
Approach-1 variants were run through the standard sentence-encoder interface.
Approach-2 variants bypassed the encoder wrapper and drove the transformer with
\texttt{inputs\_embeds}. Soft tokens were computed once over all documents
from the train split of \texttt{indonesian-nlp/wikipedia-id} on HuggingFace,
with layer-0 attention read under an eager attention backend.
The soft token's dimensionality had to match the model's hidden size, which was
asserted at load time.

\section{Results}
We report all five models on the three benchmarks. We presented the data from
two complementary angles. Tables~\ref{tab:semrel} to \ref{tab:tydiqa} show, for each
benchmark, the baseline and the best-per-\emph{strategy} score (best target
language among the seven) for each model, isolating which intervention works
best. Tables~\ref{tab:semrel-lang} to \ref{tab:tydiqa-lang} give the transposed
view, the best-per-\emph{language} score (best of the four strategies for each
target language), isolating which target language works best. In every table,
each cell that beats the model's untuned baseline is set in bold (the baseline is
bold when nothing beats it). Three last-token models (Qwen3-4B, Qwen3-8B,
Harrier-27B) and two all-token models (Nemotron-8B, KaLM-12B) are represented.
The central question was whether a purely input-side, training-free intervention
could improve these models at all, and the tables answer it clearly: in $11$ of the
$15$ model and benchmark combinations at least one intervention beats the untuned
baseline, with the best choice depending on the model and the task.

\begin{table}[htbp]
\caption{SemRel2024, Spearman correlation. Best target language per strategy.}
\begin{center}
\setlength{\tabcolsep}{3pt}
\begin{tabular}{@{}lccccc@{}}
\toprule
\textbf{Strategy} & \shortstack{\textbf{Harrier}\\\textbf{27B}} & \shortstack{\textbf{KaLM}\\\textbf{12B}} & \shortstack{\textbf{Nemotron}\\\textbf{8B}} & \shortstack{\textbf{Qwen3}\\\textbf{8B}} & \shortstack{\textbf{Qwen3}\\\textbf{4B}} \\
\midrule
Baseline               & 0.4974 & \textbf{0.4441} & 0.3645 & 0.4317 & 0.4333 \\
Text prepend           & \textbf{0.4975} & 0.4054 & 0.3634 & \textbf{0.4405} & 0.3989 \\
Text append            & 0.4878 & 0.4270 & \textbf{0.3678} & \textbf{0.4680} & 0.4320 \\
Soft-token prepend     & \textbf{0.5028} & 0.3413 & \textbf{0.3725} & 0.3466 & 0.4175 \\
Soft-token append      & 0.4878 & 0.3482 & \textbf{0.3671} & \textbf{0.5000} & \textbf{0.4774} \\
\bottomrule
\end{tabular}
\label{tab:semrel}
\end{center}
\end{table}

\begin{table}[htbp]
\caption{MIRACL, nDCG@10. Best target language per strategy.}
\begin{center}
\setlength{\tabcolsep}{3pt}
\begin{tabular}{@{}lccccc@{}}
\toprule
\textbf{Strategy} & \shortstack{\textbf{Harrier}\\\textbf{27B}} & \shortstack{\textbf{KaLM}\\\textbf{12B}} & \shortstack{\textbf{Nemotron}\\\textbf{8B}} & \shortstack{\textbf{Qwen3}\\\textbf{8B}} & \shortstack{\textbf{Qwen3}\\\textbf{4B}} \\
\midrule
Baseline               & 0.6282 & 0.6108 & 0.1099 & \textbf{0.7686} & \textbf{0.7633} \\
Text prepend           & \textbf{0.6527} & \textbf{0.7024} & 0.0134 & 0.7064 & 0.7213 \\
Text append            & \textbf{0.6442} & \textbf{0.6938} & \textbf{0.1347} & 0.7128 & 0.7138 \\
Soft-token prepend     & \textbf{0.6303} & 0.0637 & \textbf{0.1175} & 0.2707 & 0.7605 \\
Soft-token append      & \textbf{0.6486} & 0.1462 & \textbf{0.1262} & 0.6397 & 0.7206 \\
\bottomrule
\end{tabular}
\label{tab:miracl}
\end{center}
\end{table}

\begin{table}[htbp]
\caption{TyDiQA-GoldP, nDCG@10. Best target language per strategy.}
\begin{center}
\setlength{\tabcolsep}{3pt}
\begin{tabular}{@{}lccccc@{}}
\toprule
\textbf{Strategy} & \shortstack{\textbf{Harrier}\\\textbf{27B}} & \shortstack{\textbf{KaLM}\\\textbf{12B}} & \shortstack{\textbf{Nemotron}\\\textbf{8B}} & \shortstack{\textbf{Qwen3}\\\textbf{8B}} & \shortstack{\textbf{Qwen3}\\\textbf{4B}} \\
\midrule
Baseline               & 0.9688 & 0.9573 & 0.2997 & \textbf{0.9766} & 0.9732 \\
Text prepend           & \textbf{0.9783} & \textbf{0.9855} & 0.1159 & 0.9720 & 0.9694 \\
Text append            & \textbf{0.9727} & \textbf{0.9814} & \textbf{0.4086} & 0.9725 & 0.9725 \\
Soft-token prepend     & \textbf{0.9708} & 0.3746 & \textbf{0.3267} & 0.4817 & \textbf{0.9734} \\
Soft-token append      & 0.9594 & 0.5261 & \textbf{0.3401} & 0.9574 & 0.9586 \\
\bottomrule
\end{tabular}
\label{tab:tydiqa}
\end{center}
\end{table}

\begin{table}[htbp]
\caption{SemRel2024, Spearman correlation. Best strategy per target language (best of text/soft-token $\times$ prepend/append).}
\begin{center}
\setlength{\tabcolsep}{3pt}
\begin{tabular}{@{}lccccc@{}}
\toprule
\textbf{Target lang.} & \shortstack{\textbf{Harrier}\\\textbf{27B}} & \shortstack{\textbf{KaLM}\\\textbf{12B}} & \shortstack{\textbf{Nemotron}\\\textbf{8B}} & \shortstack{\textbf{Qwen3}\\\textbf{8B}} & \shortstack{\textbf{Qwen3}\\\textbf{4B}} \\
\midrule
Baseline & 0.4974 & \textbf{0.4441} & 0.3645 & 0.4317 & 0.4333 \\
English & \textbf{0.4975} & 0.4270 & \textbf{0.3725} & \textbf{0.4462} & \textbf{0.4507} \\
Polish  & 0.4960 & 0.4236 & \textbf{0.3691} & \textbf{0.4592} & 0.4302 \\
Russian & 0.4960 & 0.4200 & \textbf{0.3680} & \textbf{0.4651} & \textbf{0.4774} \\
French  & 0.4908 & 0.4135 & \textbf{0.3655} & \textbf{0.4834} & 0.4320 \\
Italian & \textbf{0.5028} & 0.4236 & \textbf{0.3693} & \textbf{0.4946} & 0.4284 \\
Spanish & 0.4954 & 0.4206 & \textbf{0.3679} & \textbf{0.5000} & 0.4299 \\
Chinese & \textbf{0.4999} & 0.4258 & \textbf{0.3707} & 0.4313 & 0.4190 \\
\bottomrule
\end{tabular}
\label{tab:semrel-lang}
\end{center}
\end{table}

\begin{table}[htbp]
\caption{MIRACL, nDCG@10. Best strategy per target language (best of text/soft-token $\times$ prepend/append).}
\begin{center}
\setlength{\tabcolsep}{3pt}
\begin{tabular}{@{}lccccc@{}}
\toprule
\textbf{Target lang.} & \shortstack{\textbf{Harrier}\\\textbf{27B}} & \shortstack{\textbf{KaLM}\\\textbf{12B}} & \shortstack{\textbf{Nemotron}\\\textbf{8B}} & \shortstack{\textbf{Qwen3}\\\textbf{8B}} & \shortstack{\textbf{Qwen3}\\\textbf{4B}} \\
\midrule
Baseline & 0.6282 & 0.6108 & 0.1099 & \textbf{0.7686} & \textbf{0.7633} \\
English & \textbf{0.6486} & \textbf{0.7011} & \textbf{0.1347} & 0.7064 & 0.7576 \\
Polish  & 0.6236 & \textbf{0.7024} & \textbf{0.1225} & 0.7016 & 0.6968 \\
Russian & 0.6278 & \textbf{0.6940} & \textbf{0.1207} & 0.7028 & 0.7178 \\
French  & 0.6232 & \textbf{0.7010} & \textbf{0.1262} & 0.6631 & 0.7458 \\
Italian & 0.6257 & \textbf{0.6979} & \textbf{0.1186} & 0.6748 & 0.7601 \\
Spanish & 0.6210 & \textbf{0.6936} & \textbf{0.1208} & 0.6982 & 0.7475 \\
Chinese & \textbf{0.6527} & \textbf{0.6970} & \textbf{0.1248} & 0.7128 & 0.7605 \\
\bottomrule
\end{tabular}
\label{tab:miracl-lang}
\end{center}
\end{table}

\begin{table}[htbp]
\caption{TyDiQA-GoldP, nDCG@10. Best strategy per target language (best of text/soft-token $\times$ prepend/append).}
\begin{center}
\setlength{\tabcolsep}{3pt}
\begin{tabular}{@{}lccccc@{}}
\toprule
\textbf{Target lang.} & \shortstack{\textbf{Harrier}\\\textbf{27B}} & \shortstack{\textbf{KaLM}\\\textbf{12B}} & \shortstack{\textbf{Nemotron}\\\textbf{8B}} & \shortstack{\textbf{Qwen3}\\\textbf{8B}} & \shortstack{\textbf{Qwen3}\\\textbf{4B}} \\
\midrule
Baseline & 0.9688 & 0.9573 & 0.2997 & \textbf{0.9766} & 0.9732 \\
English & \textbf{0.9708} & \textbf{0.9812} & \textbf{0.4086} & 0.9648 & 0.9715 \\
Polish  & \textbf{0.9707} & \textbf{0.9855} & \textbf{0.3387} & 0.9607 & 0.9667 \\
Russian & \textbf{0.9704} & \textbf{0.9807} & \textbf{0.3620} & 0.9611 & 0.9673 \\
French  & \textbf{0.9692} & \textbf{0.9813} & \textbf{0.3871} & 0.9551 & 0.9643 \\
Italian & \textbf{0.9702} & \textbf{0.9819} & \textbf{0.3749} & 0.9596 & 0.9692 \\
Spanish & 0.9686 & \textbf{0.9818} & \textbf{0.3835} & 0.9635 & 0.9648 \\
Chinese & \textbf{0.9783} & \textbf{0.9824} & \textbf{0.3681} & 0.9725 & \textbf{0.9734} \\
\bottomrule
\end{tabular}
\label{tab:tydiqa-lang}
\end{center}
\end{table}

\textbf{Training-free interventions improve most models for free.} The headline
result is that an input-side intervention, applied without any weight update,
beats the untuned baseline in $11$ of $15$ model and benchmark settings, and the
gains are frequently large. On MIRACL, KaLM-12B rises from $0.6108$ to $0.7024$
nDCG@10 ($+0.09$) and Harrier-27B from $0.6282$ to $0.6527$; on TyDiQA, KaLM
rises from $0.9573$ to $0.9855$ and the weak Nemotron-8B from $0.2997$ to
$0.4086$ ($+0.11$); on SemRel2024, Qwen3-8B rises from $0.4317$ to $0.5000$
on the Spearman correlation.

\textbf{The soft token is the strongest strategy on semantic relatedness.} On
SemRel2024 the soft token is the best intervention for four of the five models:
soft-token append raises Spearman from $0.4333$ to $0.4774$ on Qwen3-4B and from
$0.4317$ to $0.5000$ on Qwen3-8B, soft-token prepend lifts Harrier-27B to its
best score ($0.4974 \rightarrow 0.5028$), and even the weak Nemotron-8B improves
($0.3645 \rightarrow 0.3725$). The soft token also delivers Qwen3-4B's only
improvement on TyDiQA ($0.9734$ vs.\ $0.9732$).

\textbf{Retrieval splits into three model-dependent patterns.} The two retrieval
tasks do not admit a single summary; the models fall into three groups.
\emph{(i) Harrier-27B and Nemotron-8B are improved by both families.} For these
two models both the literal and the soft-token variants beat the baseline on both
retrieval tasks: Harrier rises on MIRACL ($0.6282 \rightarrow 0.6527$ literal,
$0.6486$ soft-token) and on TyDiQA ($0.9688 \rightarrow 0.9783$ literal, $0.9708$
soft-token), and Nemotron on MIRACL ($0.1099 \rightarrow 0.1347$ literal, $0.1262$
soft-token) and on TyDiQA ($0.2997 \rightarrow 0.4086$ literal, $0.3401$
soft-token). Here the training-free intervention helps whether the instruction is
kept literal or compressed into a vector.
\emph{(ii) KaLM-12B is improved only by literal instructions.} KaLM gains
substantially from the literal instruction on both tasks (MIRACL
$0.6108 \rightarrow 0.7024$, TyDiQA $0.9573 \rightarrow 0.9855$), but the soft
token collapses its retrieval (MIRACL to $0.15$/$0.06$, TyDiQA to $0.53$/$0.37$),
so for KaLM the literal instruction is the only intervention that helps.
\emph{(iii) The Qwen models are largely unmoved.}
Qwen3-4B and Qwen3-8B already score $0.76$ to $0.77$ on MIRACL and $0.97$ on
TyDiQA, and no intervention beats their MIRACL baseline; soft-token prepend even
collapses Qwen3-8B retrieval (best $0.27$ on MIRACL, $0.48$ on TyDiQA). The only
Qwen retrieval improvement anywhere is Qwen3-4B on TyDiQA, and it comes from the
soft token ($0.9734$ vs.\ $0.9732$).

\textbf{English is the most consistent positive target.}
Tables~\ref{tab:semrel-lang} to \ref{tab:tydiqa-lang} take the transposed view and
show that, of the seven target languages, English beats the untuned baseline in
the most settings ($10$ of $15$), making it the safest default choice. Chinese is
the second-most consistent target, beating the baseline in $9$ of $15$ settings. English is not always the single best language, however. Spanish edges it out for Qwen3-8B on SemRel, Chinese for Qwen3-4B and Harrier-27B on retrieval, and Polish for
KaLM-12B on retrieval. So once a target model is fixed, the exact target
language is still worth tuning rather than assuming English is optimal.

\textbf{Pooling family shapes but does not fully determine which strategy helps.}
We expected a model's pooling family to affect which strategy worked best, in particular that last-token models would benefit most from the append strategies, since append places the injected vector exactly at the position last-token pooling reads out. However, the results showed that the improvement is tied to the specific model and task, not to the pooling recipe alone.

\section{Discussion}
\textbf{Practicality.} Every intervention we studied acts only on the input: the
literal instruction adds a few tokens, and the soft token adds a single position
in embedding space, with no weight changes in either case, so all of them can be
served by standard inference engines. This is the property that motivated the
open-weight restriction: an accuracy change that would otherwise require
fine-tuning is instead obtained by a configuration at serving time, and it
transfers to a new base model without retraining.

\textbf{Limitations.} Which intervention wins is not yet predictable a priori,
and the soft token can collapse retrieval for some models. It was also derived
from a single unlabeled corpus and a fixed instruction set, and the best target
language varies by model, so the choice of instruction is not neutral. Finally,
all benchmarks are Indonesian; generalization to other mid-resource languages is
future work.

\section{Conclusion}
We presented a training-free method to improve text embeddings for Indonesian by
injecting a translation-instruction \emph{soft token}, computed once from
unlabeled Indonesian text via attention-weighted pooling, directly into the input embedding
sequence at inference, and evaluated it against literal-instruction baselines on
three Indonesian benchmarks across five open-weight models. The intervention
beat the untuned baseline in $11$ of $15$ model and task settings: the soft
token was strongest on semantic relatedness, while on retrieval the effective
choice was model-specific, and English was the most consistently useful target
language. All interventions act only on the input and can be deployed without
modifying model weights, so they transfer to a new base model for free. Future
work will study per-model instruction-language selection, make the soft token
robust for retrieval, and test whether these input-side interventions transfer
to other mid-resource languages.

\bibliographystyle{IEEEtran}
\bibliography{references}

@article{lewis2020retrieval,
  title={Retrieval-augmented generation for knowledge-intensive nlp tasks},
  author={Lewis, Patrick and Perez, Ethan and Piktus, Aleksandra and Petroni, Fabio and Karpukhin, Vladimir and Goyal, Naman and K{\"u}ttler, Heinrich and Lewis, Mike and Yih, Wen-tau and Rockt{\"a}schel, Tim and others},
  journal={Advances in neural information processing systems},
  volume={33},
  pages={9459--9474},
  year={2020}
}

@article{liu2023in,
   author = {Sheng Liu and Haotian Ye and Lei Xing and James Zou},
   journal = {arXiv preprint arXiv:2311.06668},
   title = {In-context vectors: Making in context learning more effective and controllable through latent space steering},
   year = {2023}
}

@inproceedings{stolfo2025improving,
   author = {Alessandro Stolfo and Vidhisha Balachandran and Safoora Yousefi and Eric Horvitz and Besmira Nushi},
   booktitle = {International Conference on Learning Representations},
   pages = {55790-55823},
   title = {Improving instruction-following in language models through activation steering},
   volume = {2025},
   year = {2025}
}

@article{heyman2026steer,
   author = {Geert Heyman and Frederik Vandeputte},
   journal = {arXiv preprint arXiv:2605.03907},
   title = {Steer Like the LLM: Activation Steering that Mimics Prompting},
   year = {2026}
}

@article{radevski2026compositional,
   author = {Gorjan Radevski and Kiril Gashteovski and Giwon Hong and Carolin Lawrence and Goran Glavaš},
   journal = {arXiv preprint arXiv:2601.05062},
   title = {Compositional Steering of Large Language Models with Steering Tokens},
   year = {2026}
}

@article{davarmanesh2026efficient,
   author = {Parmida Davarmanesh and Ashia Wilson and Adityanarayanan Radhakrishnan},
   journal = {arXiv preprint arXiv:2602.00333},
   title = {Efficient and accurate steering of Large Language Models through attention-guided feature learning},
   year = {2026}
}

@inproceedings{cheng2025contrastive,
   author = {Zifeng Cheng and Zhonghui Wang and Yuchen Fu and Zhiwei Jiang and Yafeng Yin and Cong Wang and Qing Gu},
   booktitle = {Proceedings of the 63rd Annual Meeting of the Association for Computational Linguistics (Volume 1: Long Papers)},
   pages = {3475-3487},
   title = {Contrastive prompting enhances sentence embeddings in llms through inference-time steering},
   year = {2025}
}

@article{liu2026llm,
   author = {Wei Liu and Eric Krokos and Kirsten Whitley and Rebecca Faust and Chris North},
   journal = {arXiv preprint arXiv:2605.01957},
   title = {LLM-Augmented Semantic Steering of Text Embedding Projection Spaces},
   year = {2026}
}

@inproceedings{lopo2025language,
   author = {Joanito Agili Lopo and Muhammad Ravi Shulthan Habibi and Tack Hwa Wong and Muhammad Ilham Ghozali and Fajri Koto and Genta Indra Winata and Peerat Limkonchotiwat and Alham Fikri Aji and Samuel Cahyawijaya},
   city = {Suzhuo, China},
   doi = {10.18653/v1/2025.mrl-main.30},
   editor = {David Ifeoluwa Adelani and Catherine Arnett and Duygu Ataman and Tyler A Chang and Hila Gonen and Rahul Raja and Fabian Schmidt and David Stap and Jiayi Wang},
   isbn = {979-8-89176-345-6},
   booktitle = {Proceedings of the 5th Workshop on Multilingual Representation Learning (MRL 2025)},
   month = {11},
   pages = {438-467},
   publisher = {Association for Computational Linguistics},
   title = {Language Surgery in Multilingual Large Language Models},
   url = {https://aclanthology.org/2025.mrl-main.30/},
   year = {2025}
}

@article{mahmoud2025improving,
   author = {Omar Mahmoud and Buddhika Laknath Semage and Thommen George Karimpanal and Santu Rana},
   journal = {arXiv preprint arXiv:2505.12584},
   title = {Improving multilingual language models by aligning representations through steering},
   year = {2025}
}

@article{enevoldsen2025mmteb,
   author = {Kenneth Enevoldsen and Isaac Chung and Imene Kerboua and Márton Kardos and Ashwin Mathur and David Stap and Jay Gala and Wissam Siblini and Dominik Krzemiński and Genta Indra Winata and Saba Sturua and Saiteja Utpala and Mathieu Ciancone and Marion Schaeffer and Gabriel Sequeira and Diganta Misra and Shreeya Dhakal and Jonathan Rystrøm and Roman Solomatin and Ömer Çağatan and Akash Kundu and Martin Bernstorff and Shitao Xiao and Akshita Sukhlecha and Bhavish Pahwa and Rafał Poświata and Kranthi Kiran GV and Shawon Ashraf and Daniel Auras and Björn Plüster and Jan Philipp Harries and Loïc Magne and Isabelle Mohr and Mariya Hendriksen and Dawei Zhu and Hippolyte Gisserot-Boukhlef and Tom Aarsen and Jan Kostkan and Konrad Wojtasik and Taemin Lee and Marek Šuppa and Crystina Zhang and Roberta Rocca and Mohammed Hamdy and Andrianos Michail and John Yang and Manuel Faysse and Aleksei Vatolin and Nandan Thakur and Manan Dey and Dipam Vasani and Pranjal Chitale and Simone Tedeschi and Nguyen Tai and Artem Snegirev and Michael Günther and Mengzhou Xia and Weijia Shi and Xing Han Lù and Jordan Clive and Gayatri Krishnakumar and Anna Maksimova and Silvan Wehrli and Maria Tikhonova and Henil Panchal and Aleksandr Abramov and Malte Ostendorff and Zheng Liu and Simon Clematide and Lester James Miranda and Alena Fenogenova and Guangyu Song and Ruqiya Bin Safi and Wen-Ding Li and Alessia Borghini and Federico Cassano and Hongjin Su and Jimmy Lin and Howard Yen and Lasse Hansen and Sara Hooker and Chenghao Xiao and Vaibhav Adlakha and Orion Weller and Siva Reddy and Niklas Muennighoff},
   doi = {10.48550/arXiv.2502.13595},
   journal = {arXiv preprint arXiv:2502.13595},
   publisher = {arXiv},
   title = {MMTEB: Massive Multilingual Text Embedding Benchmark},
   url = {https://arxiv.org/abs/2502.13595},
   year = {2025}
}

@inproceedings{jiang2024scaling,
  title={Scaling sentence embeddings with large language models},
  author={Jiang, Ting and Huang, Shaohan and Luan, Zhongzhi and Wang, Deqing and Zhuang, Fuzhen},
  booktitle={Findings of the association for computational linguistics: EMNLP 2024},
  pages={3182--3196},
  year={2024}
}

@inproceedings{zhang2024simple,
  title={Simple techniques for enhancing sentence embeddings in generative language models},
  author={Zhang, Bowen and Chang, Kehua and Li, Chunping},
  booktitle={International Conference on Intelligent Computing},
  pages={52--64},
  year={2024},
  organization={Springer}
}

@inproceedings{wang2025bridging,
  title={Bridging the language gaps in large language models with inference-time cross-lingual intervention},
  author={Wang, Weixuan and Wu, Minghao and Haddow, Barry and Birch, Alexandra},
  booktitle={Proceedings of the 63rd Annual Meeting of the Association for Computational Linguistics (Volume 1: Long Papers)},
  pages={5418--5433},
  year={2025}
}

@article{zhang2025qwen3,
  title={Qwen3 embedding: Advancing text embedding and reranking through foundation models},
  author={Zhang, Yanzhao and Li, Mingxin and Long, Dingkun and Zhang, Xin and Lin, Huan and Yang, Baosong and Xie, Pengjun and Yang, An and Liu, Dayiheng and Lin, Junyang and others},
  journal={arXiv preprint arXiv:2506.05176},
  year={2025}
}

@misc{nvidia2025llama,
  author       = {{NVIDIA}},
  title        = {llama-embed-nemotron-8b},
  howpublished = {Model card, Hugging Face Hub},
  year         = {2025},
  url          = {https://huggingface.co/nvidia/llama-embed-nemotron-8b}
}

@misc{tencent2025kalm,
  author       = {{Tencent}},
  title        = {{KaLM-Embedding-Gemma3-12B-2511}},
  howpublished = {Model card, Hugging Face Hub},
  year         = {2025},
  url          = {https://huggingface.co/tencent/KaLM-Embedding-Gemma3-12B-2511}
}

@article{zhang2023miracl,
  author  = {Zhang, Xinyu and Thakur, Nandan and Ogundepo, Odunayo and others},
  title   = {{MIRACL}: A Multilingual Retrieval Dataset Covering 18 Diverse Languages},
  journal = {Transactions of the Association for Computational Linguistics},
  volume  = {11},
  year    = {2023}
}

@article{clark2020tydi,
  author  = {Clark, Jonathan H. and Choi, Eunsol and Collins, Michael and others},
  title   = {{TyDi QA}: A Benchmark for Information-Seeking Question Answering in Typologically Diverse Languages},
  journal = {Transactions of the Association for Computational Linguistics},
  volume  = {8},
  year    = {2020}
}

@inproceedings{ousidhoum2024semrel2024,
  title={Semrel2024: A collection of semantic textual relatedness datasets for 13 languages},
  author={Ousidhoum, Nedjma and Muhammad, Shamsuddeen and Abdalla, Mohamed and Abdulmumin, Idris and Ahmad, Ibrahim and Ahuja, Sanchit and Aji, Alham and Araujo, Vladimir and Ayele, Abinew and Baswani, Pavan and others},
  booktitle={Findings of the Association for Computational Linguistics: ACL 2024},
  pages={2512--2530},
  year={2024}
}

@misc{lazarusnlp2024indonesian,
  author       = {{LazarusNLP}},
  title        = {Indonesian Sentence Embeddings},
  howpublished = {\url{https://github.com/LazarusNLP/indonesian-sentence-embeddings}},
  year         = {2024}
}

@article{kim2025one,
  title={One ruler to measure them all: Benchmarking multilingual long-context language models},
  author={Kim, Yekyung and Russell, Jenna and Karpinska, Marzena and Iyyer, Mohit},
  journal={arXiv preprint arXiv:2503.01996},
  year={2025}
}

@inproceedings{kwon2023efficient,
  author    = {Kwon, Woosuk and Li, Zhuohan and Zhuang, Siyuan and others},
  title     = {Efficient Memory Management for Large Language Model Serving with {PagedAttention}},
  booktitle = {Proc. ACM SIGOPS Symp. on Operating Systems Principles (SOSP)},
  year      = {2023}
}

@misc{harrier-oss-v1-27b,
  title = {Harrier-OSS-v1-27B: Multilingual text embeddings},
  author = {Microsoft},
  year = {2026},
  url = {https://huggingface.co/microsoft/harrier-oss-v1-27b}
}

@article{rafailov2023direct,
  title={Direct preference optimization: Your language model is secretly a reward model},
  author={Rafailov, Rafael and Sharma, Archit and Mitchell, Eric and Manning, Christopher D and Ermon, Stefano and Finn, Chelsea},
  journal={Advances in neural information processing systems},
  volume={36},
  pages={53728--53741},
  year={2023}
}

\end{document}